\documentclass[letterpaper]{article}
\usepackage[preprint]{aaai2027}
\usepackage[hyphens]{url}
\usepackage{graphicx}
\usepackage{natbib}
\usepackage{caption}
\usepackage{amsmath}
\usepackage{amssymb}
\usepackage{booktabs}
\usepackage{makecell}
\usepackage{array}

\title{Symbolic Knowledge Distillation for Auditable Credit Scoring at GXS Bank}

\author{
Yihang Zhang\textsuperscript{\rm 1},
Arif Nurhidayat\textsuperscript{\rm 2,\textdagger},
Tianhui Tan\textsuperscript{\rm 1},
Xifeng Ruan\textsuperscript{\rm 2},\\
Haojin Zhai\textsuperscript{\rm 2},
Geraldine Wong\textsuperscript{\rm 2,\textdagger},
Ke-Wei Huang\textsuperscript{\rm 1}
}
\affiliations{
\textsuperscript{\rm 1}National University of Singapore, Singapore\\
\textsuperscript{\rm 2}GXS Bank, Singapore
(\textsuperscript{\textdagger}work performed while at GXS Bank)\\
\{yh.zhang, tant, dishkw\}@nus.edu.sg\\
\{arif.nurhidayat, xifeng.ruan, haojin.zhai, geraldine.wong\}@gxs.com.sg
}

\begin{document}
\maketitle

\begin{abstract}
Financial institutions face a trade-off between predictive performance and transparency in credit scoring. Black-box models can learn complex patterns from diverse underwriting data, but banks also need scoring logic that can be inspected, reproduced, and integrated into existing decision systems. Working with GXS Bank, a Singapore digital bank, we developed TRACE-SR (TRansparent, Auditable Credit Equations via Symbolic Regression) for thin-file, self-employed applicants. The pipeline trains a high-capacity teacher and distills its predictions into compact equations through symbolic regression. Domain experts guide feature selection and review candidates under constraints on complexity, temporal stability, and the direction of selected feature effects. Governed selection produced a compact 14-term equation with an out-of-time AUC of 0.769, compared with 0.801 for the teacher. During a four-month pilot in the bank's production environment, the selected model scored incoming applications without affecting credit decisions. It met all reported prespecified checks for coverage, latency, score reproducibility, and score stability, and produced term-contribution records for the bank's reason-code mapping. These results establish the pipeline's operational feasibility within the bank's constraints; mature-outcome validation and approval gates now define the path to decision use.
\end{abstract}

\section{The Application Problem and Evidence Boundary}

Credit scoring in a digital bank creates a practical tension. Rich application, bureau, and ecosystem signals favor flexible models such as gradient-boosted trees~\cite{chen2016xgboost,ke2017lightgbm}, while model governance and existing decision infrastructure favor a small, deterministic scoring artifact. Post-hoc explainers such as SHAP and LIME can accompany a black-box model~\cite{lundberg2017shap,ribeiro2016lime}, but they introduce an additional governed component and do not make the scoring logic itself directly inspectable. In high-stakes settings, intrinsically interpretable models therefore remain attractive~\cite{rudin2019stop}.

The tension is sharpest in thin-file lending. Alternative data can extend credit access to applicants whom bureau records assess poorly~\cite{berg2020fintech}, and machine-learning models have outperformed traditional scorecards on tabular credit data~\cite{lessmann2015benchmarking,gambacorta2024machine}; yet perturbation-based explainers have documented fragilities~\cite{slack2020fooling}, and classically reviewable alternatives---scorecards and sparse integer scoring systems~\cite{siddiqi2012scorecards,ustun2016slim}---restrict the relationships the score can express. Deployed lending systems have navigated the middle ground with monotonic gradient-boosted trees and SHAP-based reason codes~\cite{wang2020smallbusiness}. The design question in this application was different: whether the scoring logic itself, rather than a model plus its explainer, could be the governed object.

At GXS Bank, a Singapore digital bank holding a banking licence issued by the Monetary Authority of Singapore, this tension arose for self-employed applicants, including micro-entrepreneurs and gig-economy workers. Their bureau histories may be limited, while application-time ecosystem signals can be sparse, heterogeneous, and temporally unstable. A high-capacity model could learn from these inputs, but the production candidate also had to be compact enough for manual review, deterministic across environments, compatible with a rule-oriented scoring interface, and capable of producing contribution-based reason codes without a separate explainer. The project was subject to the bank's internal model-risk, compliance, and validation processes under the supervisory expectations applicable to MAS-regulated financial institutions.

Symbolic regression (SR) is a natural candidate for such an artifact: it searches for compact algebraic expressions that \emph{are} the model~\cite{schmidt2009distilling}, and evolutionary variants reached credit scoring long before the current interpretability debate~\cite{ong2005gp_credit,huang2006two_stage_gp,garcia2012ec_credit_review}. But SR benchmarks assess both predictive accuracy on real-world tasks and recovery of ground-truth expressions on synthetic problems, where recovery is sensitive to noise~\cite{makke2024pathway,lacava2021contemporary}; for this application, the challenge was to preserve predictive signal from noisy, high-dimensional alternative data in equations small enough for governance review. Distilling from a regularized teacher rather than raw labels~\cite{cranmer2020symbolic,sharan2022tcp} made the search tractable.

We addressed the problem as \emph{symbolic knowledge distillation}: a high-capacity teacher (LightGBM in this deployment; the rest of the pipeline depends on the teacher only through its predictions) learned the high-dimensional relationship offline, and SR searched for closed-form students that mimicked the teacher's soft logits. The contribution of SR here is a governance-constrained search-and-selection pipeline, in which the search explores a nonlinear candidate space and risk and validation stakeholders prune and select among candidates under joint accuracy, compactness, and direction-consistency criteria. The selected candidate was evaluated in a four-month pilot in the bank's production environment. It ran in shadow mode: incoming applications were scored alongside the incumbent, and the candidate's outputs were retained for validation while the incumbent process continued to determine credit decisions.

This paper contributes: (1) a translation of credit-model governance and legacy-integration needs into concrete requirements for a distilled scoring artifact; (2) the governance-constrained search-and-selection pipeline built to those requirements, including the alternatives considered and the candidates rejected; and (3) evidence from offline out-of-time evaluation and a four-month pilot in production. A complementary public-data study provides an explicit equation and examines the pipeline's search-grammar and candidate-selection choices. We also report lessons learned and the validation and approval gates that remain before decision use.

\section{System Design}

\paragraph{Stakeholders and requirements.}
The useful unit of deployment was not merely a predictive model file. It was a governed scoring artifact that risk, validation, engineering, and compliance stakeholders could inspect and reproduce. The team first translated this need into four high-level requirements: \textbf{fidelity} (preserve useful teacher discrimination under the compactness budget, with conventional logistic regression as an operational reference); \textbf{compactness} (at most 15 interpretable inputs or terms, so the scoring logic could be reviewed and ported without a model-serving dependency); \textbf{directional consistency} (respect expert priors only for features whose direction was considered definitional); and \textbf{temporal and operational reliability} (strict temporal evaluation, stable inputs, deterministic preprocessing, offline--online parity tests, and score-distribution monitoring). These are institution-specific design choices consistent with publicly documented AI model-risk-management practice~\cite{mas2024aimrm}. Their operationalization was refined through exploratory development rounds---candidate review narrowed the grammar and produced the direction dictionary---and the final grammar, dictionary, and selection rule were frozen before validation-based selection, with the out-of-time (OOT) period unopened until model freeze. The requirements shaped both model development and the pilot plan: the pilot was designed to test integration, reproducibility, coverage, latency, score stability, and the descriptive behavior of monitored score bands.

\paragraph{Data chronology and teacher.}
The development data span April 2023 to July 2025. Applications before January 2025 formed the training period, January--February 2025 the validation period, and March--July 2025 the OOT test. All reported offline discrimination metrics are computed on the frozen OOT period. The binary outcome records whether a 90+ days-past-due (DPD) event is observed within a 12-month post-origination window. During development, outcomes were used as available at the August 2025 data cutoff: events observed by then counted as positives, and retained accounts without an observed event as provisional non-events where the 12-month window was still open. Maturity trimming enforced a minimum seasoning requirement; for the most recent cohorts, observed history was necessarily shorter than the full window. The candidate was frozen at that cutoff, before the pilot began; the reported OOT metrics were later recomputed on fully seasoned labels for the same frozen candidate, with no re-selection, refitting, or preprocessing change. Candidate variables---more than 200---were organized into four source segments aligned with the data-governance taxonomy: bureau records, ecosystem activity summaries, channel (application and session) signals, and profile information. Restricted personal attributes were excluded from the feature pool before model search, and profile inputs comprised policy-approved, decision-time declared information. A three-stage reliability filter then produced approximately 40 teacher inputs (roughly ten per segment): information-value screening; correlation-cluster pruning, retaining the most predictive member of each Spearman-correlation cluster; and stability-weighted selection, in which normalized feature importance is discounted by a segment-aware weight on the feature's Population Stability Index (PSI), so that time-volatile signals are disfavored before modeling rather than patched afterwards (recorded configurations without this penalty admitted unstable features and showed 2--4\,pp lower student retention, i.e., student/teacher AUC ratio; Appendix~C). An enterprise LLM assisted candidate organization and transformation ideation from sanitized schema descriptions and aggregate statistics only; every accepted transformation came from a policy-approved allow-list and passed human review, and the LLM selected no features, coefficients, or candidates. The teacher was a depth-regularized LightGBM classifier tuned by Bayesian optimization under a gap-penalized objective that rewards validation AUC and precision--recall AUC (PR-AUC) while penalizing the train--validation AUC gap beyond a small tolerance: on noisy thin-file data, tuning purely for validation AUC drifts toward configurations that exploit transient patterns, and a distilled student inherits that instability (recorded configurations without the penalty showed 10--15\,pp lower student retention; Appendix~C). Rather than train the student directly on binary outcomes, the teacher produced continuous soft logits $z_T(x)=\log[p_T(x)/(1-p_T(x))]$---the soft targets (or soft labels) used throughout---a smoother regression target for SR; development outcome labels were still used for validation, and fully seasoned outcomes for the final OOT evaluation. This follows the broader use of distillation to compress complex models~\cite{bucila2006model,hinton2015distill} and of symbolic students to recover compact structure from learned models~\cite{cranmer2020symbolic,sharan2022tcp}.

\paragraph{Search grammar and candidate strategies.}
SR automatically constructs candidate equations from permitted variables and operators, exploring transformations and interactions without specifying each term in advance; domain experts define the search constraints and review the resulting candidates. The operator allow-list and expression-size budget were tightened over successive review rounds as risk stakeholders rejected transcendental functions and higher-order interactions; the final governance grammar retained only elementary arithmetic composition. A single global search over the full pool is computationally expensive and poorly aligned with segment-level governance, so the search was decomposed into segment-level fits, using PySR~\cite{cranmer2023interpretable} with operator set $\{+,-,\times\}$ and a 12-node expression-size cap per segment equation, combined in three ways---each yielding a single deterministic scoring expression. \emph{Two-step (modular)}: fit one equation $h_g$ per segment independently and combine by ridge regression, $z_S(x)=\gamma_0+\sum_g \gamma_g\,h_g(x^{(g)})$; if one data source changes, only its segment equation needs retraining. \emph{Additive (sequential)}: fit segments in a priority order on successive residuals starting from $r^{(0)}=z_T$,
\begin{equation}
h_g\leftarrow\mathrm{SRFit}\big(x^{(g)},r^{(g-1)}\big),\quad r^{(g)}=r^{(g-1)}-\gamma_g h_g,
\end{equation}
so core bureau signals drive the baseline score and alternative data captures only the residual. \emph{Top-$K$ stack (ensemble)}: pool Pareto-frontier candidates across segments, select the top $K$ by validation AUC, and combine standardized candidates with a logistic combiner---maximizing fidelity at the cost of requiring the combiner to preserve global directionality. With parallel segment fitting, the full search completed in under an hour on a single workstation, well within a quarterly refresh cadence.

\paragraph{Direction dictionary and constrained refit.}
Domain experts assigned each eligible feature a direction $s_j\in\{-1,0,+1\}$: $\pm1$ where a stable, auditable economic rationale existed, and $0$ where the relationship may be population-dependent or non-monotone, so that an uncertain economic story would not become a hard modeling assumption. Candidates that could fit the data only by violating an assigned direction were rejected. Candidate coefficients were re-estimated by ridge regression against the teacher logits. For the selected additive linear candidate, each term is a single feature, $h_j(x)=x_j$, so the refit imposes the direction dictionary directly:
\begin{align}
\min_{\beta}\quad &\sum_i\Big[z_T(x_i)-\beta_0-\sum_j\beta_j x_{ij}\Big]^2
 +\alpha\lVert\beta\rVert_2^2,\\
\text{s.t.}\quad &s_j\beta_j\geq 0\quad\text{for } j \text{ with } s_j\neq0,
\end{align}
which yields coefficient-sign consistency on the constrained subset (hard sign feasibility). For nonlinear or interacting candidates encountered during search, compliance was an empirical directional screen---finite-difference marginal effects on development data: each constrained feature was perturbed by one rescaled unit with the remaining inputs held fixed, and a candidate was marked as violating $s_j$ when the averaged effect carried the opposite sign beyond a small tolerance. Features with $s_j=0$ cannot violate by construction, and coefficient signs were not read as proof of global monotonicity for such expressions.

\section{Governance-Constrained Candidate Selection}

\paragraph{Alternatives considered.}
Prior deployed credit systems show that monotonic gradient-boosted trees with SHAP-based reason codes can operate under lending constraints~\cite{wang2020smallbusiness}. Table~\ref{tab:decisions} records the alternatives considered here and the design decision each rejection produced. Direct teacher serving and teacher-plus-SHAP preserved the highest measured discrimination but retained a model-serving dependency or added a second governed artifact. Logistic regression on the full pool produced a familiar deterministic artifact at 0.749 OOT AUC with approximately 40 inputs. The Explainable Boosting Machine (EBM)~\cite{lou2013ga2m,nori2019interpretml} matched the teacher's 0.801, but its piecewise representation far exceeds the 15-term budget of a closed-form scoring interface.

\begin{table*}[t]
\centering
\small
\setlength{\tabcolsep}{5pt}
\begin{tabular}{@{}p{0.21\textwidth}p{0.16\textwidth}p{0.27\textwidth}p{0.25\textwidth}@{}}
\toprule
Candidate or approach & What it offered & Why it was not advanced & Resulting design decision \\
\midrule
Direct teacher serving & AUC .801 & model-serving dependency; not closed form & teacher kept offline \\
Teacher + SHAP & AUC .801 & separately governed explanation artifact & direct term contributions required \\
EBM & AUC .801 & exceeds interface representation budget & closed-form $\le$15-term budget retained \\
Transcendental / deep expressions & broader search space & manual-review and portability burden & grammar tightened to $\{+,-,\times\}$ \\
Unconstrained SR candidates & broader search space & 2--4 direction violations & selective direction dictionary \\
Top-$K$ stack & best KS (.416) & one direction violation from stacking & additive candidate advanced \\
\midrule
Additive SR (selected) & AUC .769; 14 terms; 0 violations & --- & pilot candidate \\
\bottomrule
\end{tabular}
\caption{Design-decision record: alternatives and search candidates, why each was not advanced, and the design change that resulted. Performance figures are retrospective OOT summaries; candidate selection used validation data only.}
\label{tab:decisions}
\end{table*}

\paragraph{What the archived record shows.}
The archived development record (Table~\ref{tab:decisions}) indicates the constraints were binding, not cosmetic; the entries are associations from nonfactorial development configurations (Appendix~C). Configurations without the direction priors produced candidates with 2--4 directional violations. Relaxing the complexity caps changed recorded retention by up to roughly 3\,pp across configurations---in both directions---while allowing expression bloat: an unconstrained budget did not reliably buy accuracy, only size. On the teacher side, recorded soft-label configurations showed 4--6\,pp higher student retention than their hard-label counterparts. The component-level records appear in Appendix~C. Throughout, data-science staff maintained the candidate frontier, credit-risk and domain experts owned the direction dictionary and candidate review, and engineering owned parity, coverage, and latency checks.

\paragraph{Selection outcome.}
Candidate selection used validation data only: zero direction violations and the 15-term budget were hard constraints; AUC was the primary ranking metric because the candidate was intended as a portfolio-wide ranking score across policy cutoffs, with PR-AUC and the Kolmogorov--Smirnov statistic (KS) as secondary diagnostics; and the OOT period was evaluated only after model freeze. After model freeze, the additive candidate recorded the best OOT AUC among the symbolic alternatives, no recorded direction violations, and the simplest deployment semantics. The comparison was not one-dimensional (Table~\ref{tab:strategies}): the stacked candidate was the most parsimonious and scored highest on KS, but coefficient reweighting during stacking introduced a single direction violation (correlated components absorbing weight until a constrained feature's net contribution flips sign), and the two-step candidate led on PR-AUC. The stacked candidate, despite the highest KS, was therefore excluded by the zero-violation hard constraint, whereas the selected additive candidate satisfied the joint accuracy and direction-consistency criteria and entered the pilot. This rejection illustrates why the directional screen must be applied to the final composed scoring function: coefficient reweighting can change a constrained feature's net effect. The additive form is a \emph{selection outcome} under those joint criteria: the search did produce competitive candidates with interaction terms, and the zero-violation additive candidate also happened to record the highest AUC of the three strategies. Selection closed with a freeze: the equation, its refit coefficients, and the preprocessing were versioned as a single bundle, which the pilot's prespecified checks---offline--production parity, workflow coverage, in-path latency---then verified in the live scoring path.

\section{Offline Evaluation}

Table~\ref{tab:offline} reports discrimination on the March--July 2025 OOT period; labels are observable only for accounts originated under the historical policy, no reject inference is attempted, and OOT metrics were computed retrospectively, after labels seasoned, on applications predating the model freeze. Retention CIs use 1{,}000 bootstrap resamples. The selected additive student attained 0.769 AUC---a gap of 0.032 to the teacher's 0.801---versus 0.749 for an $L_2$ logistic regression on the same $\sim$40 inputs; its 14 linear terms sat below the 15-term budget. EBM is an interpretable nonlinear reference, not a deployment candidate.

\begin{table}[t]
\centering
\small
\setlength{\tabcolsep}{2.2pt}
\begin{tabular}{@{}lccc@{}}
\toprule
Model & AUC & $\Delta$AUC & Representation \\
\midrule
Logistic regression & .749 & $-$.052 & $\sim$40 features \\
Two-step SR & .758 & $-$.043 & 12--14 terms \\
Additive SR & \textbf{.769} & $-$\textbf{.032} & 14 terms \\
Top-$K$ stack & .768 & $-$.033 & 10--12 terms \\
LightGBM teacher & .801 & 0 & $>$1{,}000 params. \\
EBM reference & .801 & .000 & piecewise additive \\
\bottomrule
\end{tabular}
\caption{Out-of-time performance on the self-employed segment. $\Delta$AUC is relative to the teacher. Bank-side bootstrap intervals exist only for teacher-relative AUC ratios (Appendix~C); per-row OOT predictions are not available outside the bank, so paired $\Delta$AUC intervals cannot be recomputed.}
\label{tab:offline}
\end{table}

\begin{table}[t]
\centering
\small
\setlength{\tabcolsep}{3.4pt}
\begin{tabular}{@{}lccccc@{}}
\toprule
Candidate & AUC & PR-AUC & KS & Lin./Int.\ terms & Viol. \\
\midrule
Two-step   & .758 & \textbf{.401} & .403 & 10\,/\,2 & 0 \\
Additive   & \textbf{.769} & .382 & .388 & 14\,/\,0 & \textbf{0} \\
Top-$K$ stack & .768 & .366 & \textbf{.416} & 8\,/\,2 & 1 \\
\bottomrule
\end{tabular}
\caption{Symbolic candidates on the OOT test period. Lin./Int.\ = counts of linear and interaction terms; the stacked candidate's single violation arose from coefficient reweighting during stacking.}
\label{tab:strategies}
\end{table}

\paragraph{Scope of the baseline comparison.}
Baselines in Table~\ref{tab:offline} were fitted on the full selected feature pool ($\sim$40 features) with hard labels; under the bank's disclosure restrictions, this paper does not report a bank-side comparison against a selection-matched sparse challenger---terms chosen by a conventional sparse method such as $L_1$ or forward selection from the same feature pool, under the same soft targets, direction constraints, and 15-term budget---and the 40-input hard-label logistic model is an operational reference. The bank evidence thus establishes that a compact symbolic bundle can retain useful offline discrimination and operate reliably in the production scoring path.

\paragraph{Public analogue with matched baselines.}
On the public Taiwan credit-default dataset~\cite{yeh2009comparisons}, where the comparison can be fully disclosed, a public analogue of the pipeline provides an explicit scoring equation and tests its search-grammar and selection choices. The selected symbolic student reaches a test AUC of 0.761. Table~\ref{tab:taiwanmain} reports paired comparisons against linear baselines matched to it in successive respects---the same 13-feature pool, the same soft-target fitting, and, in the strictest case, a linear student fitted to the same four selected input features, the same teacher logits, and the same sign constraints, but restricted to an additive linear basis---so the comparison isolates the searched functional basis. The student's advantage over every matched linear baseline is 0.027--0.034 AUC and significant under paired DeLong tests~\cite{delong1988comparing}; across five split-and-search seeds, the margins over the full-pool $L_2$ logistic regression ($+0.017$ to $+0.034$) and the strictly matched linear student ($+0.016$ to $+0.032$, refit per seed) remained positive, with per-seed DeLong tests likewise significant; we treat these splits as sensitivity analyses, since their test sets overlap. Under the bank's final grammar ($\{+,-,\times\}$, 12 nodes, no logarithm), the margin over the full-pool logistic regression disappears ($+0.001$, $p=0.79$) while the strictly matched-student margin persists at $+0.013$. Separately, a linear-artifact mirror of the wider-grammar experiment shows forward and exhaustive best-subset selection reaching 0.743 versus 0.729 for the SR-selected linear subset---yet still 0.019 below the wider-grammar SR student: the searched functional basis, not subset choice, carries the public-data benefit (Appendix~A). As on the bank data, the EBM reference exceeds the symbolic student on Taiwan. The analogue shows that, in a public-data experiment whose protocol summary, selected equation, matched baselines, and paired results are disclosed, the selected symbolic student achieved higher AUC than feature- and target-matched linear students. Sparse selection over an expanded library of precomputed transformations and interactions is left for future comparison. The protocol, exclusion and direction settings (zero violations), and extended results, including PR-AUC, are in Appendix~A.

Because the Taiwan student is fully disclosable, it also serves as a worked example of the artifact class. The selected equation, in full, is
\begin{multline}
\hat z(\tilde x) = 0.926\big[\log(\widetilde{\mathrm{paystat}}-0.74)-\log(\widetilde{\mathrm{avgpay}}+0.54)\big]\\
 + 1.252\,\widetilde{\mathrm{bill}} - 0.603\,\widetilde{\mathrm{loglim}}\cdot\log(\widetilde{\mathrm{bill}}) - 1.26,
\end{multline}
with inputs rescaled to training scale, $\tilde x = x/\sigma_x + c_x$ (frozen constants in Appendix~A): $\widetilde{\mathrm{paystat}}$ is the clipped repayment-status sum, $\widetilde{\mathrm{avgpay}}$ the average payment, $\widetilde{\mathrm{bill}}$ the average bill, and $\widetilde{\mathrm{loglim}}$ the log credit limit. The payment segment carries the constrained directions; the account-profile segment contains a multiplicative credit-limit-by-billing interaction that none of the linear baselines in Table~\ref{tab:taiwanmain} can express. The equation can be read, checked against the direction dictionary, and reimplemented.

\begin{table}[t]
\centering
\small
\setlength{\tabcolsep}{3.2pt}
\begin{tabular}{@{}lccc@{}}
\toprule
Baseline & AUC & $\Delta$AUC & DeLong $p$ \\
\midrule
Logistic regression ($L_2$, 13 feats.) & .728 & $+.034$ & $2\times10^{-10}$ \\
LASSO-LR ($L_1$, 13 feats.) & .728 & $+.034$ & $1\times10^{-10}$ \\
Distilled linear (soft labels) & .732 & $+.030$ & $3\times10^{-9}$ \\
Matched linear student (4 feats.) & .729 & $+.032$ & $3\times10^{-12}$ \\
EBM (constrained reference) & .773 & $-.012$ & $2\times10^{-5}$ \\
\bottomrule
\end{tabular}
\caption{Public Taiwan analogue: paired test-set comparisons against the SR student (AUC .761). Positive $\Delta$ favors SR; differences use unrounded AUCs.}
\label{tab:taiwanmain}
\end{table}

\paragraph{Data governance and responsible-use statement.}
Raw identifiers and raw transaction line items were excluded from the modeling table, and no customer-level records appear in this paper. To protect proprietary portfolio and model information, we withhold the bank model's exact sample counts, feature identities, thresholds, and final equation; we report temporal splits, aggregate model sizes, OOT performance, and pilot operational metrics (the study population contains several thousand applications). Throughout the study period, TRACE-SR outputs did not determine any customer outcome.

\section{Pilot Evaluation in Production}

\begin{figure}[t]
\centering
\includegraphics{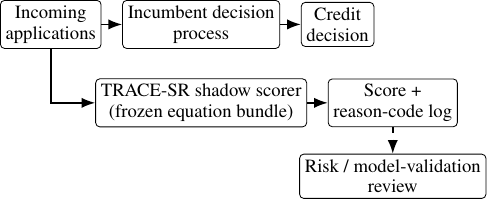}
\caption{Pilot system boundary. Shadow outputs had no effect on approval, pricing, limits, or customer communication; the incumbent process retained decision authority throughout.}
\label{fig:boundary}
\end{figure}

\paragraph{Pilot design.}
The additive equation was integrated into the self-employed underwriting workflow in a parallel configuration from August through November 2025. It scored every application entering the monitored workflow from the same application-time inputs as the production pipeline, writing scores and reason-code records for monitoring and review, while the incumbent process retained decision authority (Figure~\ref{fig:boundary}).
The shadow outputs were reviewed by the bank's risk or model-validation stakeholders as part of a pre-deployment assessment.
Pilot operational analyses use the August--November 2025 scoring window; offline development and OOT results use the historical partitions above. The fixed-vintage outcome follow-up tracks the same August--November cohorts using delinquency outcomes observed at a later snapshot, with later cohorts right-censored at the reported endpoints' horizons.

\paragraph{Reason codes.}
Each term's contribution is computed directly on the frozen preprocessing scale---the reference point is pinned by the versioned constants in the audit bundle, so rankings are well-defined for a given frozen bundle---then ranked and mapped through an institution-controlled reason dictionary; no independently sampled attribution procedure sits in the serving path. The pilot checked deterministic generation and monitored reason-code ranking distributions across monthly cohorts; user-comprehension and reason-semantics evaluation belong in a registered pre-deployment protocol alongside parity, latency, and drift checks; pre-deployment evaluation against held-out production data is likewise emerging practice for enterprise AI systems~\cite{maharaj2025evaluation}. Appendix~D illustrates the reason-code procedure end to end on the public analogue, with auditor-facing worked examples.

\paragraph{Operational evidence.}
Table~\ref{tab:ops} maps the pilot's evidence onto deployment claims. Every application entering the monitored workflow received a score with no fallback; the maximum offline--online difference stayed below $10^{-6}$ and in-path p99 latency below 1\,ms. Score PSI relative to training was 0.089 (requirement $<0.25$), computed as $\sum_b (P_b-Q_b)\ln(P_b/Q_b)$ over training-fixed score bins. Parity recomputed each application's score offline from the stored inputs and frozen bundle against the production-logged score; latency covers the full in-path computation (preprocessing, equation evaluation, contribution generation) once inputs are available.
Together these checks form a student-independent assurance workflow: prespecified acceptance requirements, frozen monitoring bands, and a fixed-vintage outcome protocol.

\begin{table}[t]
\centering
\small
\setlength{\tabcolsep}{2.6pt}
\begin{tabular}{@{}p{0.30\columnwidth}p{0.33\columnwidth}p{0.24\columnwidth}@{}}
\toprule
Deployment claim & Evidence & Status \\
\midrule
Executes in the live path & 100\% workflow coverage; no fallback & established (shadow) \\
Offline and online agree & max abs.\ difference $<10^{-6}$ & established \\
Runtime fits the interface & in-path p99 scoring latency $<1$ ms & established \\
Distribution is monitorable & train-to-pilot PSI 0.089 ($<0.25$) & established (4 months) \\
Improves credit decisions & no decision use; selected, censored outcomes & not established \\
Decision deployment & gates 1--5, Table~\ref{tab:gates} & pending \\
\bottomrule
\end{tabular}
\caption{Deployment-readiness evidence from the August--November 2025 pilot.}
\label{tab:ops}
\end{table}

\paragraph{Descriptive monitored-band follow-up.}
Appendix~B reports applicant-coverage and delinquency-rate ratios at two prespecified, score-specific monitoring bands: each score uses its own frozen threshold, the groups overlap and differ in size, outcomes are observed only for incumbent-originated accounts with no reject inference, and later vintages are right-censored. These quantities specify monitoring for a future controlled rollout. These analyses are how the retained shadow outputs were used: band coverage was tracked monthly against the incumbent, and the fixed-vintage follow-up feeds the gate-1 assessment.

\section{Evidence Boundary, Lessons Learned, and Path to Deployment}

\begin{table}[!t]
\centering
\footnotesize
\setlength{\tabcolsep}{2.2pt}
\begin{tabular}{@{}>{\raggedright\arraybackslash}p{0.16\columnwidth}>{\raggedright\arraybackslash}p{0.33\columnwidth}>{\raggedright\arraybackslash}p{0.20\columnwidth}p{0.12\columnwidth}@{}}
\toprule
Gate & Required evidence & Owner & Status \\
\midrule
1. Mature outcomes & 90+ DPD discrimination and calibration & model validation & pending \\
2. Comparative review & incumbent-relative and subgroup assessment & validation + risk & pending \\
3. Model approval & independent challenge and approval & governance \mbox{committees} & pending \\
4. Policy approval & thresholds and decision policy & credit risk + business & pending \\
5. Controlled rollout & capped champion--challenger, monitored rollback & risk + engineering & planned \\
\bottomrule
\end{tabular}
\caption{Remaining deployment gates for the frozen shadow challenger.}
\label{tab:gates}
\end{table}

\paragraph{Scope of claim.}
The evidence establishes operational feasibility---integration, determinism, coverage, latency, score stability, deterministic reason-code generation---in the production scoring path. Band-level signals were descriptive, directionally mixed, and right-censored---monitoring evidence, not benefit estimates. It does not establish production adoption, portfolio impact, or an isolated bank-side contribution of symbolic search. Evidence comes from one institution, one segment, and four months; the incumbent's training details are undisclosed, and score agreement was moderate (rank correlation $\approx0.3$, consistent with different inputs: the incumbent is bureau-based; TRACE-SR draws on ecosystem and application-time signals), so band comparisons reflect different orderings.

\paragraph{Where the search paid, and where it did not.}
The search contributes a functional basis that sparse linear selection cannot propose: on Taiwan, a credit-limit-by-billing interaction that no matched linear student can express, and a margin over the strictly matched linear student that persisted even under the bank's narrower grammar ($+0.013$). Subset choice alone does not carry this value: restricted to linear artifacts, conventional subset selection beat the SR-selected subset on public data, and measured value appeared only where the grammar admitted transformations and interactions. Because this value depends on the data, a validation package should register a conventional sparse challenger before candidate selection and shadow deployment.

\paragraph{Confidentiality changes the reproducibility contract.}
The bank model's exact equation, feature definitions, counts, and thresholds cannot be disclosed, so reproducibility splits: externally, the reported protocol, aggregate evidence, and the public analogue in Appendix~A; internally, the audit bundle governance review consumes (equation, frozen constants, direction dictionary, parity tests, monitoring definitions).

\paragraph{Current status and deployment gates.}
As of submission the candidate is not approved for decision use: it remains a frozen shadow challenger, deferred pending the fixed-vintage outcome assessment and the next model-validation review; the next decision is gate~1 (Table~\ref{tab:gates}).
The pilot's assurance harness feeds gate~1 directly and is designed to be reused unchanged at gate~5's capped champion--challenger split (band-level delinquency, PSI, reason-code distributions, parity; rollback on any breach). Maintenance is planned: search and refit complete within an hour, fitting a quarterly refresh-and-revalidation cycle with the bundle versioned as one unit; progression is conditional on gates~2--5.

\bibliography{references}

\appendix

\section{A: Public-Analogue Protocol and Full Results}
\label{app:taiwan}

\paragraph{Data and split.}
UCI Taiwan credit-card default data~\cite{yeh2009comparisons}: 30{,}000 accounts, 22.1\% default rate. Thirteen features were constructed from the raw fields: the credit limit and its logarithm $\log(1+\text{limit})$; education; age; the most recent repayment status; the worst of the six repayment statuses and the sum of their positive values; six-month averages of bill and payment amounts; the payment-to-bill ratio $\overline{\text{pay}}/(|\overline{\text{bill}}|+1)$; average and most-recent utilization, $\overline{\text{bill}}/(\text{limit}+1)$ and $\text{bill}_1/(\text{limit}+1)$; and the payment-to-limit ratio $\overline{\text{pay}}/(\text{limit}+1)$. Eight of these (limit, age, the two averages, and the four ratios) were winsorized at 1st/99th-percentile thresholds fitted on the training split and applied frozen to validation and test. Sex and marital status were excluded from the feature pool; education and age were retained with $s_j=0$. The bank's restricted-attribute exclusion list is broader: the analogue mirrors the exclusion step, not the bank's full list. Stratified 64/16/20 train/validation/test split (random seed 42).

\paragraph{Pipeline.}
Teacher: depth-regularized LightGBM (2{,}000 trees maximum, learning rate 0.03, depth/leaf grids selected on the validation split with a train--validation gap penalty), producing soft logits $z_T$. Before SR, each feature is rescaled by its training-split standard deviation and shifted so the training minimum equals one, $\tilde x = x/\sigma_x + c_x$, permitting bare logarithms. The frozen constants for the selected equation's inputs are: average bill $\sigma{=}58{,}269.80$, $c{=}1$; log credit limit $\sigma{=}0.939355$, $c{=}{-}8.805069$; average payment $\sigma{=}7{,}485.870$, $c{=}1$; repayment-status sum $\sigma{=}3.569583$, $c{=}1$. To four decimals, the selected equation is $\hat z = {0.9255[\log(\widetilde{\mathrm{paystat}}-0.7438)-\log(\widetilde{\mathrm{avgpay}}+0.5393)]} + 1.2518\,\widetilde{\mathrm{bill}} - 0.6032\,\widetilde{\mathrm{loglim}}\cdot\log(\widetilde{\mathrm{bill}}) - 1.2629$; the main-text display rounds it. SR: PySR with binary operators $\{+,-,\times\}$, a $\log$ unary, and a 14-node expression cap, fitted by sequential additive residual fitting over two governance segments (payment behavior; account profile), followed by sign-constrained ridge refit to $z_T$---the additive strategy of the bank pipeline. Direction constraints on five features (repayment-status measures $+1$; payment level and payment ratio $-1$); zero violations in the selected student. The analogue's compliance check: each constrained feature is perturbed by $+1$ rescaled unit on a 400-row random subsample of development data (fixed seed), the remaining inputs held fixed; a violation is an averaged prediction effect of opposite sign with magnitude above $10^{-6}$. For the printed wider-grammar equation, compliance moreover holds \emph{globally}, not only on the development sample: the two constrained features it contains each enter through a single monotone logarithmic term, so the sign of each marginal effect is fixed over the entire input domain.

\paragraph{Baselines.}
All baselines use the identical 13-feature pool, split, and preprocessing: $L_2$ logistic regression; $L_1$ (LASSO) logistic regression ($C$ selected on validation); a \emph{distilled linear} model (ridge regression on $z_T$, matching the student's fitting target); logistic regression restricted to the four SR-selected features; a \emph{strictly matched linear student} (the same four selected input features, fitted to $z_T$ under the same sign constraints, restricted to an additive linear basis); and a direction-constrained EBM. Significance: paired DeLong tests~\cite{delong1988comparing} and paired bootstrap on the common test set (Table~\ref{tab:taiwanstats}).

\begin{table}[h]
\centering
\small
\setlength{\tabcolsep}{3.0pt}
\begin{tabular}{@{}lcccc@{}}
\toprule
Model & AUC & PR-AUC & Feats. & Viol. \\
\midrule
Logistic regression ($L_2$) & .728 & .509 & 13 & 1/5 \\
LASSO-LR ($L_1$) & .728 & .509 & 13 & 1/5 \\
Distilled linear (soft labels) & .732 & .501 & 13 & 1/5 \\
LR on SR-selected features & .734 & .492 & 4 & 0/2 \\
Matched linear student & .729 & .487 & 4 & 0/2 \\
SR student & .761 & .501 & 4 & 0/2 \\
EBM (constrained) & .773 & .539 & 13 & 0/5 \\
LightGBM teacher & .783 & .564 & 13 & --- \\
\bottomrule
\end{tabular}
\caption{Taiwan credit-default test-set results (single 20\% holdout). Viol.\ counts direction violations over the constrained features carrying nonzero contribution in each model.}
\label{tab:taiwan}
\end{table}

\begin{table}[h]
\centering
\small
\setlength{\tabcolsep}{2.2pt}
\begin{tabular}{@{}lccc@{}}
\toprule
Comparison & $\Delta$AUC & 95\% CI & DeLong $p$ \\
\midrule
SR vs.\ logistic regr. & $+.034$ & [.023, .045] & $2\times10^{-10}$ \\
SR vs.\ LASSO & $+.034$ & [.023, .045] & $1\times10^{-10}$ \\
SR vs.\ distilled lin. & $+.030$ & [.020, .040] & $3\times10^{-9}$ \\
SR vs.\ LR on SR features & $+.027$ & [.019, .036] & $1\times10^{-10}$ \\
SR vs.\ matched lin.\ student & $+.032$ & [.023, .042] & $3\times10^{-12}$ \\
SR vs.\ EBM & $-.012$ & [$-$.017, $-$.006] & $2\times10^{-5}$ \\
Teacher vs.\ SR & $+.021$ & [.015, .027] & $6\times10^{-11}$ \\
\bottomrule
\end{tabular}
\caption{Paired AUC comparisons. Each difference is the first model minus the second, computed from unrounded AUCs.}
\label{tab:taiwanstats}
\end{table}

\paragraph{Differences from the bank pipeline.}
The bank pipeline uses four source segments (versus two here), a larger feature pool ($\sim$40 versus 13), strict temporal splits (versus a stratified random split, as the Taiwan data carry no usable timestamps), institution-specific stability screening, and expert review rounds that a public analogue cannot reproduce. The analogue's search grammar is also wider than the bank's final governance grammar: it permits a $\log$ unary and a 14-node cap, whereas the bank's review rounds converged on $\{+,-,\times\}$ with a 12-node cap. On PR-AUC (Table~\ref{tab:taiwan}), the paired bootstrap interval for the student's difference from the full-pool logistic regression ($-0.008$) includes zero, and the student exceeds the four-feature restricted baseline; the analogue's claim concerns ranking performance (AUC) against feature- and target-matched linear students.

\paragraph{Linear-artifact mirror.}
To separate term selection from the searched basis, we compared selection paths that all produce a four-term additive linear artifact from the same pool, teacher logits, and constraints: the SR-selected subset (test AUC .729), an $L_1$-distilled subset (.719), greedy forward selection (.743), and exhaustive best-subset search over all $\binom{13}{4}$ subsets by validation AUC (.743; the same subset as forward selection). Two facts follow. As a route to a linear artifact, SR's subset is not the best available: conventional selection finds a better four-feature linear model. But even the exhaustive-best linear artifact trails the SR student by $0.019$ AUC (DeLong $p\approx10^{-6}$): on this dataset the search's measured value lies in the transformed and interacting terms, not in subset choice, consistent with the bank-grammar sensitivity below.

\paragraph{Seed robustness.}
Across five split-and-search seeds (0--3 and the reported 42), the SR student's test AUC was $0.761\pm0.006$ (mean~$\pm$~SD; range .751--.766); its margin over the full-pool logistic regression was $+0.024\pm0.007$ (range $+0.017$ to $+0.034$), and its margin over the strictly matched linear student---refit per seed on that seed's SR-selected features and teacher logits---was $+0.023\pm0.007$ (range $+0.016$ to $+0.032$), each positive and DeLong-significant in every seed; the EBM reference exceeded the student in every seed. The five splits resample one dataset with overlapping test sets. Seed 42 was the predesignated primary split, carried over from the original experiment configuration; seeds 0--3 were added as sensitivity analyses, and the primary split shows the largest of the five margins. The selected equation varies across seeds (four to six features), while the payment-behavior core (average payment; repayment-status sum), the additive two-segment form, and direction compliance (zero violations in all seeds) persist.

\paragraph{Bank-grammar sensitivity.}
Because the analogue's grammar is wider than the bank's final governance grammar, we reran the primary split under the bank grammar: $\{+,-,\times\}$ with a 12-node cap and no unary operators. The selected student reaches AUC 0.729. Its margin over the full-pool logistic regression disappears ($+0.001$, DeLong $p=0.79$), while its margin over the strictly matched linear student---the same five selected input features, teacher logits, and sign constraints, restricted to an additive linear basis---remains positive and significant ($+0.013$, 95\% CI $[+0.008, +0.016]$, $p<10^{-9}$), carried by multiplication-built quadratic and interaction terms. On this dataset, the larger margins in Table~\ref{tab:taiwanstats} were observed under the wider grammar, which permits a logarithm unary and a 14-node cap; the two changes were varied together. The basis-search advantage over a strictly matched linear student persists under either grammar.

\section{B: Monitored-Band Coverage and Outcome Follow-Up}
\label{app:bands}

The pilot compared TRACE-SR and the incumbent Production Score (PS) at two prespecified, score-specific monitoring bands. Both thresholds were fixed before the pilot window began, and shadow outcomes played no role in their selection; the calibration procedure and numeric values are institution-confidential. For each score, the monitored band contains the applications meeting that score's own frozen threshold, so the two score-defined groups overlap and need not be equal in size. Table~\ref{tab:bands} reports the monthly applicant-coverage ratios (TRACE-SR band / PS band): at the two score-specific median-risk thresholds the challenger's band held 16--38\% more applications across the four evaluated months. As the challenger did not affect decisions, these are score-band simulation estimates. The low-risk threshold sits deep in the score tail, where the two models' orderings diverge most and the simulation extrapolates furthest from the incumbent's operating region.

\begin{table}[h]
\centering
\small
\begin{tabular}{@{}lcccc@{}}
\toprule
 & Aug & Sep & Oct & Nov \\
\midrule
Low-risk band    & 2.63 & 1.70 & 2.41 & 2.00 \\
Median-risk band & 1.38 & 1.22 & 1.16 & 1.18 \\
\bottomrule
\end{tabular}
\caption{Monthly applicant-coverage ratios at the two prespecified monitoring thresholds (simulation, not realized decisions).}
\label{tab:bands}
\end{table}

As outcomes began to season, the same fixed pilot vintages were followed without redefining the monitored population. Because TRACE-SR did not affect decisions, outcomes are observable only for accounts originated under the incumbent policy; no reject inference is attempted. Table~\ref{tab:followup} reports observed delinquency-rate ratios for the two score-defined groups, with percentile-bootstrap intervals ($B{=}1{,}000$; the frozen thresholds are held fixed across resamples).
The 30-DPD signal was mixed, while the early 90-DPD ratios were below one in both bands. Right-censoring applies: at the outcome snapshot, taken in the first half of 2026, no pilot vintage had yet reached the full 12-month horizon. The earliest August 2025 pilot cohort reaches 12-month maturity around August 2026, and the full August--November 2025 window matures through late 2026; the gate-1 fixed-vintage assessment (Table~\ref{tab:gates}) follows this schedule. These are descriptive, observational checks on score-defined groups; they neither compare randomized decision policies nor demonstrate a reduction in defaults.

\begin{table}[h]
\centering
\small
\setlength{\tabcolsep}{3.8pt}
\begin{tabular}{@{}lcc@{}}
\toprule
Endpoint & Low-risk band & Median-risk band \\
\midrule
30 DPD & .85 [.50, .99] & 1.36 [1.20, 2.00] \\
Early 90 DPD & .28 [.00, .33] & .90 [.00, .99] \\
\bottomrule
\end{tabular}
\caption{Observed TRACE-SR/PS delinquency-rate ratios in the fixed-vintage follow-up; percentile-bootstrap 95\% intervals in brackets.}
\label{tab:followup}
\end{table}

\section{C: Archived Development Comparison Record}
\label{app:ablation}

Table~\ref{tab:ablation} reproduces the development-period component record: archived development comparisons. Retention denotes the raw student/teacher AUC ratio (chance level 0.5 not subtracted). The bank-side bootstrap 95\% intervals on this ratio are: logistic regression .935 [.89, .98]; two-step .946 [.91, .98]; additive .960 [.93, .99]; top-$K$ .958 [.93, .99]. Entries are ranges across configurations considered during development; a dash means the retention change was not recorded in the approved evidence set. The ranges are diagnostic records.

\begin{table}[h]
\centering
\small
\begin{tabular}{@{}lcp{3.2cm}@{}}
\toprule
Removed & $\Delta$Ret. & Failure mode \\
\midrule
Gap penalty (teacher) & $-$10--15 pp & Severe overfitting \\
PSI penalty (teacher) & $-$2--4 pp & Unstable features selected \\
Direction priors (SR) & --- & 2--4 violations \\
Complexity caps (SR) & $\pm$3 pp & Expression bloat \\
Soft labels (SR) & $-$4--6 pp & Noise propagation \\
\bottomrule
\end{tabular}
\caption{Recorded differences associated with omitted components (archived development comparisons).}
\label{tab:ablation}
\end{table}

\begin{table*}[t]
\centering
\small
\setlength{\tabcolsep}{4pt}
\begin{tabular}{@{}rrrcccccccl@{}}
\toprule
 & & & & \multicolumn{4}{c}{Contribution (logit)} & & & \\
\cmidrule(lr){5-8}
Limit & Avg.\ bill & Avg.\ pay & Status sum & Delay & Payment & Bill & Limit & Score & PD & Codes \\
\midrule
20{,}000 & 19{,}367 & 750 & 5 & $+1.73$ & $+0.12$ & $0.00$ & $+0.37$ & $0.11$ & .528 & RC01, RC03 \\
160{,}000 & 595 & 440 & 4 & $+1.56$ & $+0.14$ & $+0.26$ & $-0.01$ & $-0.16$ & .460 & RC01, RC05 \\
120{,}000 & 47{,}848 & 1{,}667 & 10 & $+2.29$ & $+0.05$ & $-0.08$ & $+0.04$ & $0.21$ & .552 & RC01, RC02 \\
470{,}000 & 295{,}509 & 11{,}752 & 3 & $+1.35$ & $-0.48$ & $+1.88$ & $-0.82$ & $-0.17$ & .457 & RC04, RC01 \\
\bottomrule
\end{tabular}
\caption{Worked examples of declined applicants from the public Taiwan test set (reference logit $-2.10$; decline threshold PD $0.335$). The fourth applicant's average bill is at the frozen 99th-percentile winsorization cap.}
\label{tab:rcexamples}
\end{table*}

\section{D: Reason-Code Validation on the Public Analogue}
\label{app:reasons}

\begin{table}[t]
\centering
\small
\setlength{\tabcolsep}{3pt}
\begin{tabular}{@{}ll>{\raggedright\arraybackslash}p{3.5cm}@{}}
\toprule
Code & Driver & Text \\
\midrule
RC01 & repayment-status sum $\uparrow$ & Recent repayment delays on this account \\
RC02 & average payment $\downarrow$ & Low repayment amounts in recent months \\
RC03 & credit limit $\downarrow$ & Low credit limit \\
RC04 & average bill $\uparrow$ & High outstanding balance \\
RC05 & average bill $\downarrow$ & Little or no recent card balance \\
\bottomrule
\end{tabular}
\caption{Direction-aware reason dictionary for the Taiwan student.}
\label{tab:rcdict}
\end{table}

\begin{table}[t]
\centering
\small
\setlength{\tabcolsep}{3pt}
\begin{tabular}{@{}lc@{}}
\toprule
Check (declined applicants) & Result \\
\midrule
Score reconstruction from contributions & max error $2\times10^{-15}$ \\
Direction-inconsistent codes & 0 / 1{,}200 \\
\addlinespace
\multicolumn{2}{@{}l}{\emph{Unchanged codes (top reason / top-two set)}} \\
$\pm1\%$ noise on monetary inputs (20 draws) & 100\% / 99.7\% \\
$\pm5\%$ noise on monetary inputs (20 draws) & 99.98\% / 99.1\% \\
Bootstrap refit of coefficients (200) & 100\% / 99.9\% \\
Reference = validation medians & 100\% / 99.4\% \\
Reference = training means & 81.6\% / 68.1\% \\
\addlinespace
Code-distribution PSI, train vs.\ test & 0.0017 \\
Rank agreement with teacher (perm.) & 0.80 (0.59) \\
Same top-two set as teacher (perm.) & 51\% (30\%) \\
\bottomrule
\end{tabular}
\caption{Reason-code validation on the Taiwan test set. Perm.: permutation baseline.}
\label{tab:rcvalid}
\end{table}

The fully disclosed Taiwan student (Appendix~A) illustrates the reason-code procedure end to end in a simplified example: each of the 6{,}000 test accounts is treated as an applicant, an illustrative policy declines the 20\% with the highest predicted default probability (1{,}200 applicants), and the reason dictionary, reference applicant, and two-code rule were chosen for this illustration. Except for the bootstrap refit in Table~\ref{tab:rcvalid}, all results use the frozen equation and constants; computed from the four-decimal equation and constants in Appendix~A, scores match the saved test logits to within $4\times10^{-4}$, with the same test AUC of 0.761.

\paragraph{From contributions to reason codes.}
Each input's contribution is its term value minus the value at a frozen reference applicant (training-split medians: credit limit 140{,}000; average bill 20{,}838; average payment 2{,}405; repayment-status sum 0), so the contributions sum exactly to the score's difference from the reference logit ($-2.10$). The single interaction term, $\widetilde{\mathrm{loglim}}\cdot\log(\widetilde{\mathrm{bill}})$, is split between its two inputs by the exact two-player Shapley rule, which keeps the procedure deterministic. The two largest positive contributions are mapped to reason codes through a direction-aware dictionary (Table~\ref{tab:rcdict}): for the unconstrained average bill ($s_j=0$), the issued text follows the direction of the applicant's deviation from the reference.

\paragraph{Fidelity, stability, and agreement.}
Table~\ref{tab:rcvalid} summarizes the validation over the 1{,}200 declined applicants. Contributions reconstruct the score to floating-point precision, and no issued code contradicts its text: every code's input moved in the direction the text states. The codes are robust to input noise and to coefficient re-estimation, and their distribution is stable from training to test declines. They also agree with the teacher's TreeSHAP attributions, aggregated to the same four concepts, well above a permutation baseline.

\paragraph{Design implications.}
The validation also explains three design choices. First, the reference point is a governed parameter: validation medians in place of training medians leave the top-two set unchanged for 99.4\% of declines, whereas training means change it for 32\%, so the reference must be frozen and versioned with the equation. Second, unconstrained inputs need direction-aware texts: 46.5\% of balance-related codes arise from low rather than high balances, which a single ``high balance'' text would mislabel. Third, the issued set is shaped by concentration and actionability: the repayment-delay code is the top reason for 97.9\% of declines, so the second code carries most of the applicant-specific information, which is why two codes are issued; and the low-credit-limit code, faithful to the model but referring to an issuer-set input, is exactly the kind of text a comprehension and actionability review should examine.

\paragraph{Auditor-facing examples.}
Table~\ref{tab:rcexamples} shows how an auditor traces four declines, chosen to cover different code combinations, from inputs through contributions to the issued codes; each score equals the reference logit plus the four contributions, up to rounding.

\end{document}